\documentclass[11pt]{article}

\usepackage[utf8]{inputenc}
\usepackage[T1]{fontenc}
\usepackage{lmodern}
\usepackage[margin=1in]{geometry}
\usepackage{amsmath,amssymb}
\usepackage{graphicx}
\usepackage{booktabs}
\usepackage{multirow}
\usepackage{tabularx}
\usepackage{float}
\usepackage{xcolor}
\usepackage{changepage}
\usepackage{url}
\usepackage[numbers,sort&compress]{natbib}
\usepackage[colorlinks=true,linkcolor=blue,citecolor=blue,urlcolor=blue]{hyperref}
\usepackage{authblk}
\usepackage{caption}
\newcommand{\HFR}{\mathrm{HFR}}

\newlength{\extralength}
\newcommand{\backsection}[2]{\section*{#1}#2\par}

\newcommand{\linksupplementary}[1]{the project repository}
\newcommand{\authorcontributions}[1]{\backsection{Author Contributions}{#1}}

\newcommand{\institutionalreview}[1]{\backsection{Institutional Review Board Statement}{#1}}
\newcommand{\informedconsent}[1]{\backsection{Informed Consent Statement}{#1}}
\newcommand{\dataavailability}[1]{\backsection{Data Availability Statement}{#1}}

\newcommand{\conflictsofinterest}[1]{\backsection{Conflicts of Interest}{#1}}
\newcommand{\abbreviations}[2]{\backsection{#1}{#2}}
\newcommand{\appendixtitles}[1]{}

\newcommand{\reftitle}[1]{}
\newcommand{\PublishersNote}[1]{}
\title{Is It the Brain or the Scanner? Virtual Rescanning Audits AI-Based Autism Diagnosis Across Hospitals}

\author[1]{Parham Shafie\thanks{Corresponding author: \href{mailto:peter.shafie@cna.nl.ca}{peter.shafie@cna.nl.ca}}}
\author[1]{John Cumby}
\author[2]{Matthew Hamilton}
\affil[1]{School of Business and Information Technology, College of the North Atlantic, St. John's, NL, Canada}
\affil[2]{Department of Computer Science, Memorial University of Newfoundland, St. John's, NL, Canada}
\date{}

\begin{document}
\maketitle

\begin{abstract}
Would an AI model give the same diagnosis if the same person were scanned at a different hospital? Accuracy cannot answer this question. We propose Riemannian virtual rescanning (RVR), which simulates each participant's connectivity at every other hospital, and the Hospital Flip Rate (HFR), the percentage of participants whose prediction changes at least once. We also train models on virtual rescans (RVR training) to improve consistency. For autism (ABIDE~I, 20 sites) and ADHD (ADHD-200, 7 sites), baseline models were 69.7\% and 60.5\% accurate, yet predictions changed for 30.9\% and 35.9\% of participants. Harmonization with MIDA reduced these rates by 43\% and 90\% without a significant change in accuracy. On ABIDE, adding RVR training lowered the rate from 17.6\% to 15.0\% (corrected $p=0.04$) at equivalent accuracy. In simulation, virtual and true rescans agreed for 94\% of participant--hospital pairs ($\kappa=0.76$). The HFR is a simple, label-free check of whether predictions depend on the hospital.
\end{abstract}

\noindent\textbf{Keywords:} multi-site neuroimaging; harmonization; prediction consistency; Riemannian geometry; functional connectivity; autism; ADHD; model auditing

\section{Introduction}
\label{sec:intro}

Imagine that a model predicts autism from a child's brain scan. A parent or clinician might ask whether the model would give the same answer if another hospital scanned the same child that day using a different scanner and protocol. Standard measures of model performance cannot answer this question.

Researchers use resting-state functional MRI (rs-fMRI) to study whether machine learning can help identify neurodevelopmental conditions such as autism spectrum disorder (ASD) and attention-deficit/hyperactivity disorder (ADHD) \cite{nielsen2013,abraham2017,heinsfeld2018,dadi2019}. An individual hospital often has too few scans to train a model reliably. Consortia such as ABIDE \cite{dimartino2014} and ADHD-200 \cite{adhd2012} increase statistical power by pooling scans from many hospitals.

Pooling introduces a challenge. Hospitals differ in their scanners, acquisition sequences and patient populations. These differences can leave recognizable patterns in the scans, known as \emph{site effects} \cite{yu2018,glocker2019,wachinger2021}. Researchers try to reduce these effects through \emph{harmonization}. Common approaches include statistical batch correction with ComBat \cite{johnson2007,fortin2017,yu2018,chen2022covbat}, domain adaptation with Maximum Independence Domain Adaptation (MIDA) \cite{yan2018mida,kunda2023} and deep learning \cite{dinsdale2021}.

Researchers typically train a model on all but one hospital and test it on the remaining hospital. They repeat this process for each site and report accuracy, sensitivity, specificity and the area under the receiver operating characteristic curve (AUC) \cite{abraham2017,traut2022,kunda2023}. These measures summarize performance across people. Even two models with identical accuracy can disagree about individual patients \cite{marx2020,black2022}. Models with similar validation results can also behave differently when the data change \cite{damour2022}.

Dependence on the source of clinical data can hinder safe deployment \cite{zech2018,kelly2019,futoma2020}. In brain imaging, this raises an important question: how much of a model's prediction reflects the individual's brain connectivity, and how much reflects the hospital where the scan was acquired?

The most direct way to investigate this question is to scan the same individuals at multiple hospitals and compare the model's predictions. Such traveling-subject studies exist \cite{yamashita2019,noble2017multisite}, but they are expensive, typically involve small samples, and are unavailable across all sites in ABIDE and ADHD-200. Consequently, the extent to which individual predictions depend on the scanning hospital remains difficult to assess.

\begin{figure}[H]
\begin{adjustwidth}{-\extralength}{0cm}
\centering
\includegraphics[width=\linewidth]{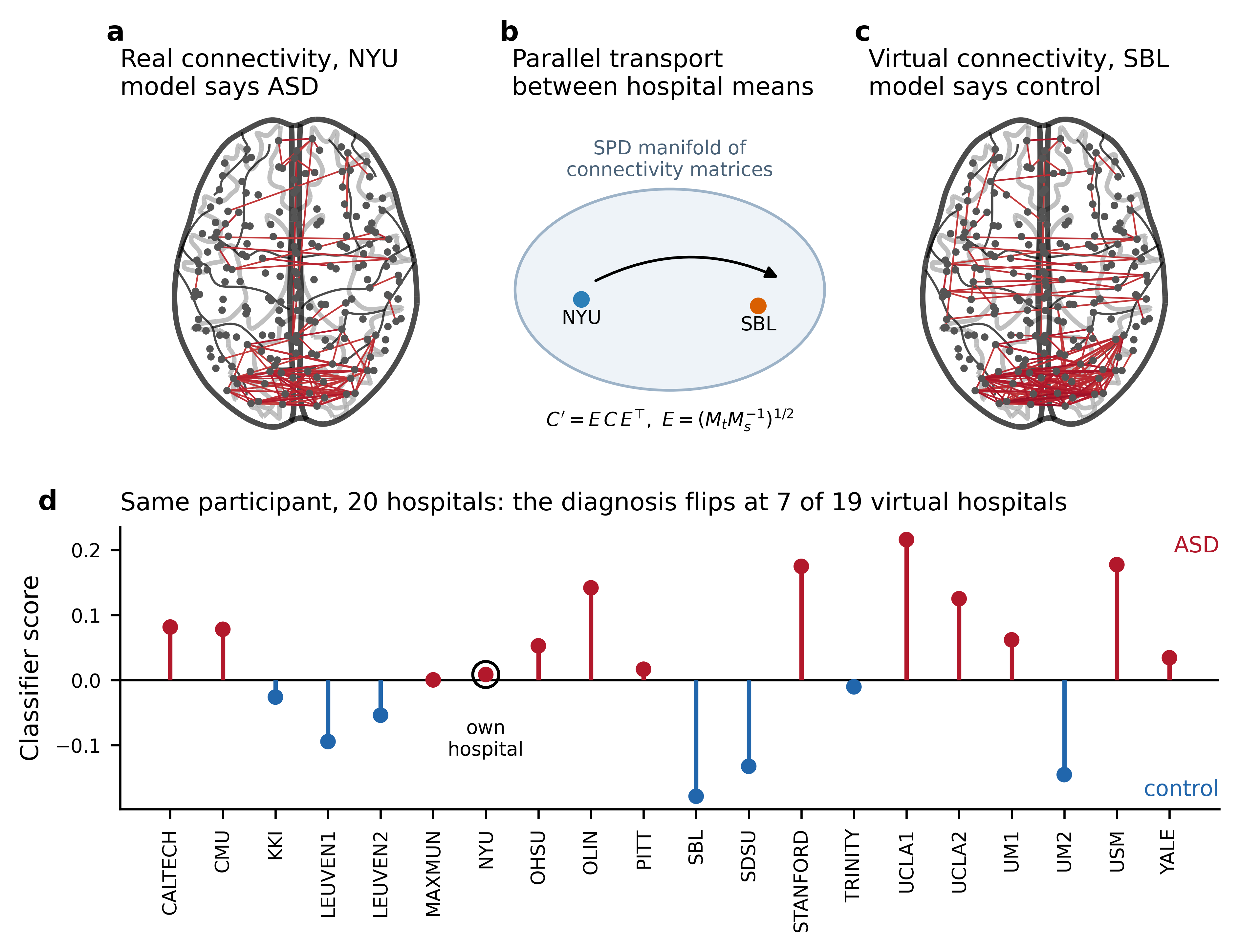}
\caption{Riemannian virtual rescanning, illustrated on one real ABIDE participant with autism scanned at NYU (New York University). (a) Connectivity of the real scan (strongest 0.5\% of correlations among 200 CC200 regions). (b) The scan is moved from the NYU mean to the mean of SBL (Social Brain Lab, Netherlands) by parallel transport on the manifold of SPD matrices (schematic, not to scale). (c) The resulting virtual rescan at SBL. (d) Baseline classifier scores for the same participant at all 20 hospitals, labelled by ABIDE site code (see Fig.~\ref{fig:matrices}); positive scores mean autism. The diagnosis at the participant's own hospital (circled) is correct but close to the decision boundary, and it flips at 7 of 19 virtual hospitals. This participant was chosen for illustration; most participants who flip do so at only a few hospitals (Fig.~\ref{fig:validation}d).}
\label{fig:concept}
\end{adjustwidth}
\end{figure}

We propose a computational way to study this question. Consider a participant scanned at hospital A. We first describe how their scan differs from the average scan at A. We then use the average scan at hospital B as the new reference and carry the participant's pattern of differences to B. We call the result a \emph{virtual rescan} (Fig.~\ref{fig:concept}). Repeating this procedure for every other hospital lets us check whether the model changes its prediction.

Here, a scan is represented by a functional connectivity matrix. Each entry describes how closely the activity of two brain regions varies over time. With enough independent observations or with regularization, as used here, these matrices are symmetric positive-definite (SPD). Their Riemannian geometry \cite{pennec2006,varoquaux2010} lets us compute a mean matrix for each hospital and transfer individual differences between means by parallel transport \cite{yair2019,ng2014}. Previous studies used this operation to reduce site differences by aligning all hospitals to a common reference \cite{zanini2018,rodrigues2019,simeon2022}. We use each hospital in turn as the reference to study how site differences affect predictions.

We call a change from the original prediction a \emph{flip}. The Hospital Flip Rate (HFR) is the percentage of participants who experience at least one flip across virtual hospitals. We also use virtual rescans as additional training examples to improve consistency. We evaluated this approach on ABIDE~I using the multi-site autism classifier developed by Kunda et al.\ \cite{kunda2023} and repeated the analysis on ADHD-200. Our study makes four contributions.

\begin{enumerate}
\item \textbf{Riemannian virtual rescanning (RVR).} We simulate scans of the same person at multiple hospitals using existing connectivity data. A site classifier identified the intended hospital in at least 99.6\% of virtual rescans. Diagnostic performance and individual identity were largely preserved. In simulation, virtual and ground-truth rescans agreed on whether a flip occurred for 94\% of participant--hospital pairs.
\item \textbf{The Hospital Flip Rate.} We introduce a consistency measure that works with any classifier and requires no additional labels or scans. Despite stable group accuracy, baseline predictions changed for about one in three participants under virtual rescanning.
\item \textbf{RVR training.} We train the model to assign the same label to multiple versions of each participant's scan. On ABIDE, combining RVR training with MIDA more than halved the baseline HFR (30.9\% to 15.0\%). Compared with MIDA alone, a leading published approach, the relative reduction was 15\% ($p=0.002$, Bonferroni-corrected $p=0.04$). Accuracy and AUC met our criteria for equivalence.
\item \textbf{Evaluating harmonization.} We assessed MIDA and ComBat by measuring changes in individual predictions. The largest reduction in HFR was 90\% with MIDA on ADHD-200. Accuracy alone missed this benefit because it showed no statistically significant improvement.
\end{enumerate}

\section{Related Work}
\label{sec:related}

\subsection{Multi-site connectome-based diagnosis}
ABIDE \cite{dimartino2014} and ADHD-200 \cite{adhd2012} have become standard datasets for evaluating multi-site rs-fMRI classification. The Preprocessed Connectomes Project also provides processed versions \cite{craddock2013pcp,bellec2017}. A typical analysis uses a brain atlas such as CC200 \cite{craddock2012} to divide the brain into regions. Researchers extract a time series for each region, estimate a connectivity matrix and train a linear model or neural network \cite{nielsen2013,abraham2017,heinsfeld2018}. Reported autism classification performance on ABIDE~I is moderate, with accuracies of about 70\% \cite{kunda2023} , and an international benchmark challenge reported an AUC of about 0.7 \cite{traut2022}. Systematic comparisons identify tangent-space embedding as one of the most reliable ways to represent covariance or correlation matrices \cite{varoquaux2010,dadi2019,pervaiz2020}. This approach expresses each matrix as a set of features relative to a shared reference.

\subsection{Harmonization and domain adaptation}
ComBat adjusts each feature for site differences in location and scale. It uses empirical Bayes shrinkage to estimate these additive and multiplicative effects \cite{johnson2007}. Researchers have adapted ComBat to diffusion MRI \cite{fortin2017}, functional connectivity \cite{yu2018}, lifespan data \cite{pomponio2020} and covariance structure \cite{chen2022covbat}. Other approaches include adversarial unlearning \cite{dinsdale2021} and site-harmonized feature selection \cite{ingalhalikar2021}.

Domain adaptation aims to learn features that are statistically independent of the site. MIDA \cite{yan2018mida} searches for a kernel subspace in which the features reveal as little as possible about the hospital. It measures this dependence using the Hilbert--Schmidt independence criterion \cite{gretton2005}. Kunda et al.\ combined MIDA with tangent-space connectivity and participant characteristics. At the time, they reported the best leave-one-site-out results on ABIDE \cite{kunda2023}.

A recent review identified three common ways to assess harmonization. Researchers measure how much site information remains, how much biological information survives and how well a model predicts the outcome \cite{hu2023}. To our knowledge, these studies did not assess whether harmonization makes predictions for the same person more consistent across hospitals.

\subsection{Riemannian geometry of connectivity}
The set of SPD matrices forms a curved space called a Riemannian manifold. For positive-definite covariance and correlation matrices, the affine-invariant metric \cite{pennec2006} defines distances on this cone. It gives us a way to compute means and closed-form expressions for geodesics (shortest paths) and parallel transport (moving a direction along a path).

In brain--computer interfaces \cite{barachant2012}, researchers align data across sessions or participants by moving each group's mean to the identity matrix \cite{zanini2018} or using Procrustes alignment \cite{rodrigues2019}. Researchers have also formalized parallel transport for domain adaptation on SPD matrices \cite{yair2019} and used it to transfer connectivity matrices between groups for classification \cite{ng2014}. Simeon et al.\ used a rigid log-Euclidean translation to harmonize connectivity across ADHD-200 sites \cite{simeon2022}. These methods reduce differences between groups. We use the same geometry to simulate those differences and measure their effect on individual predictions.

\subsection{Traveling subjects and measurement reliability}
Traveling-subject studies scan the same people at several sites. This design separates differences in measurement from differences in the populations sampled \cite{yamashita2019}. It is the gold standard for studying site effects, but such data are rare and unavailable across all sites in ABIDE or ADHD-200. Our computational approach has an important limitation. Each hospital's mean reflects both its scanning procedures and the people it scans. We discuss the consequences below.

\subsection{Prediction consistency and model multiplicity}
Research outside neuroimaging shows how test-set averages can hide important differences between individuals. \emph{Predictive multiplicity} occurs when models with nearly equal accuracy disagree about many individuals \cite{marx2020,black2022}. \emph{Underspecification} occurs when models perform equally well in validation but behave differently as the data distribution changes \cite{damour2022}.

We study a related clinical question. For a fixed model and participant, how does the prediction change when the hospital changes? The HFR measures this dependence without requiring diagnostic labels, making it suitable for evaluating prediction consistency across hospitals.

\section{Materials and Methods}
\label{sec:methods}

\subsection{Data}
We analyzed two public, de-identified rs-fMRI datasets (Table~\ref{tab:data}). We collected no new data.

\textbf{Autism.} We used ABIDE~I data processed by the Preprocessed Connectomes Project with the C-PAC pipeline \cite{craddock2013pcp}. Preprocessing included band-pass filtering and omitted global signal regression. Regional time series came from the CC200 atlas \cite{craddock2012}. Following Kunda et al.\ \cite{kunda2023}, we included all 1035 participants with usable data from 20 hospitals (505 with ASD and 530 typically developing controls).

\textbf{ADHD.} We used the ADHD-200 Preprocessed release (Athena pipeline) \cite{bellec2017} and its CC200-based time series for 190 regions. Seven hospitals contributed 930 participants with diagnostic labels (357 with ADHD and 573 typically developing controls). We excluded Brown because its labels were unavailable.

The two releases use different versions of CC200. Corresponding brain regions overlapped only partially (median Dice coefficient 0.39). We therefore analyzed the datasets separately and never combined their features.

\begin{table}[H]
\begin{adjustwidth}{-\extralength}{0cm}
\centering
\caption{Datasets. Age is mean $\pm$ SD in years.}
\label{tab:data}
\small
\begin{tabular}{lcc}
\toprule
 & ABIDE I & ADHD-200 \\
\midrule
Condition & Autism spectrum disorder & ADHD \\
Hospitals (sites) & 20 & 7 \\
Participants & 1035 & 930 \\
Patients / controls & 505 / 530 & 357 / 573 \\
Age, patients & $17.1 \pm 8.5$ (7.0--64.0) & $11.7 \pm 3.0$ (7.2--20.9) \\
Age, controls & $16.8 \pm 7.4$ (6.5--56.2) & $12.2 \pm 3.4$ (7.1--26.3) \\
Male, patients / controls & 88\% / 82\% & 78\% / 52\% \\
Participants per hospital & 26--175 & 50--257 \\
Atlas (regions) & CC200 (200) & CC200, Athena (190) \\
Preprocessing & C-PAC, filtered, no GSR & Athena \\
\bottomrule
\end{tabular}
\end{adjustwidth}
\end{table}

\subsection{Connectivity features and classifiers}
For each participant $i$, we estimated the correlation matrix $C_i$ of the regional time series with Nilearn \cite{abraham2014}, using its default Ledoit--Wolf shrinkage estimator. Following Kunda et al.\ \cite{kunda2023}, we then computed second-order \emph{Tangent Pearson} features. Each column of $C_i$ describes how one region connects with all other regions. We treated these connectivity profiles as signals, estimated their covariance (again with Ledoit--Wolf shrinkage) and expressed the resulting matrices in the tangent space at their group mean \cite{varoquaux2010}. The features therefore describe how similarly pairs of regions connect to the rest of the brain, relative to a reference shared by all participants. RVR operates on the first-order matrices $C_i$, and virtual rescans then pass through the same feature pipeline.

Following Kunda et al.\ \cite{kunda2023}, we fitted the tangent space once using all participants, including those at the test hospital, without using diagnostic labels. We converted each tangent matrix into a vector and added participant characteristics using the original authors' encoding. These characteristics included sex, age, full-scale IQ and handedness. For ABIDE, the baseline also included eye status during scanning, whereas the MIDA models, as in the original code, did not. The comparison between MIDA and the baseline therefore also differs in this one characteristic, whereas MIDA and RVR+MIDA used identical inputs.

We evaluated every model using leave-one-hospital-out cross-validation. In each round (fold), we trained the classifier on all hospitals except hospital $k$ and tested it on hospital $k$. Each hospital served as the test site once. We pooled the held-out predictions to calculate accuracy, balanced accuracy (the average of sensitivity and specificity), sensitivity, specificity and AUC.

\subsubsection{Baseline} We trained a ridge classifier on connectivity features and participant characteristics. Within each training fold, we used five-fold cross-validation to select the regularization strength from $\{0.25, 0.5, 0.75\}$.

\subsubsection{MIDA} We reproduced the best-performing model of Kunda et al.\ \cite{kunda2023}. We first transformed the tangent features using a radial basis function (RBF) kernel. MIDA then projected them into a subspace that retained high feature variance while reducing dependence on hospital identity. We encoded each hospital with a separate binary indicator and measured dependence using the Hilbert--Schmidt independence criterion \cite{yan2018mida,gretton2005}.

The original study used a \emph{transductive} design. This means that the projection used features and hospital identifiers from all participants, including those at the test hospital, without using diagnoses. We selected model settings separately in each fold by inner cross-validation on the training hospitals alone. We tuned the trade-off parameter $\mu \in \{0.5, 0.75, 1\}$, the subspace dimension $h \in \{50, 150, 300\}$ and the ridge regularization strength.

\subsubsection{ComBat} We also evaluated ComBat, a widely used harmonization method \cite{johnson2007,yu2018}. We estimated site parameters from all real scans without using diagnoses, adjusted the tangent features and trained a ridge classifier. Our ComBat implementation could not incorporate participant characteristics in the same way as the other models. For a comparable baseline, we therefore trained a ridge classifier on tangent features alone.

\subsection{Riemannian virtual rescanning (RVR)}
\label{sec:vr}
To simulate a rescan, we need two reference matrices. The first represents the participant's original hospital $s$ and the second represents the destination hospital $t$. For each hospital, we computed the Riemannian (Fr\'echet) mean of its participants' correlation matrices. We denote these means by $M_s$ and $M_t$.

Let $\mathcal{S}^{+}_{p}$ denote the space of $p\times p$ SPD matrices with the affine-invariant metric \cite{pennec2006}. Parallel transport along the geodesic from $M_s$ to $M_t$ carries tangent vectors between the two reference points. The corresponding transformation of a connectivity matrix $C$ is \cite{yair2019}
\begin{equation}
\begin{aligned}
\Gamma_{s\to t}(C) &= E_{st}\, C\, E_{st}^{\top},\\
E_{st} &= (M_t M_s^{-1})^{1/2} = M_s^{1/2}\big(M_s^{-1/2} M_t M_s^{-1/2}\big)^{1/2} M_s^{-1/2}.
\end{aligned}
\label{eq:transport}
\end{equation}
The transformation sends $M_s$ exactly to $M_t$. Before rescaling, the transformed scan is as far from $M_t$ as the original scan was from $M_s$, measured by Riemannian distance. For example, a scan equal to the mean at its original hospital maps to the mean at the destination. For participant $i$, we define the virtual rescan at hospital $t$ as
\begin{equation}
\tilde C_i^{(t)} = \mathrm{corr}\big(\Gamma_{s(i)\to t}(C_i)\big)
\end{equation}
where $s(i)$ denotes the original hospital and $\mathrm{corr}(\cdot)$ rescales a covariance matrix to a correlation matrix. With $S$ hospitals, each participant has one real scan and $S-1$ virtual rescans (Fig.~\ref{fig:concept}). Creating these scans requires no diagnostic labels.

We processed all versions of a participant's scan using the same tangent-space reference and, where applicable, the same MIDA projection. We also kept the classifier fixed. The model that scored every version was the one trained without the participant's original hospital.

\subsection{The Hospital Flip Rate}
We compare each virtual prediction with the prediction on the real scan. For example, suppose a participant has four virtual rescans and the prediction changes at just one hospital. This person counts once among participants with any flip, and their individual flip frequency is one in four.

For $n$ participants, let $\hat y_i^{(s(i))}$ denote participant $i$'s original prediction and $\hat y_i^{(t)}$ the prediction at virtual hospital $t$. The indicator $\mathbb{1}$ equals one when the condition in brackets holds and zero otherwise. We calculate two rates.
\begin{align}
\HFR_{\text{any}} &= \frac{1}{n}\sum_{i=1}^{n} \mathbb{1}\Big[\exists\, t \neq s(i):\ \hat y_i^{(t)} \neq \hat y_i^{(s(i))}\Big], \label{eq:hfr}\\
\HFR_{\text{mean}} &= \frac{1}{n}\sum_{i=1}^{n} \frac{1}{S-1}\sum_{t\neq s(i)} \mathbb{1}\Big[\hat y_i^{(t)} \neq \hat y_i^{(s(i))}\Big].
\end{align}
We use \emph{HFR} throughout to mean $\HFR_{\text{any}}$, the proportion of participants with at least one flip. Each participant counts at most once, regardless of how many hospitals change the prediction. The second measure, $\HFR_{\text{mean}}$, averages each participant's flip frequency. It estimates the probability of a flip at a randomly selected alternative hospital.

To locate the largest changes, we also calculate a hospital-by-hospital matrix $F_{st}$. Each entry gives the proportion of participants from hospital $s$ whose prediction changes when we simulate a scan at hospital $t$.

Any classifier that produces a decision can be evaluated with the HFR, even when diagnostic labels are unavailable. However, a classifier that assigns everyone the same label has an HFR of zero. To distinguish useful consistency from this failure, we report AUC and balanced accuracy alongside HFR and plot discrimination against consistency (Fig.~\ref{fig:auc_flip}).

\subsection{Validation of the virtual rescans}
A useful virtual rescan should resemble scans from the destination hospital while retaining information about the original participant. We tested four properties.
\begin{enumerate}
\item \textbf{Hospital fidelity.} Can a classifier identify the intended hospital? We trained a site classifier on real scans and recorded how often it assigned virtual rescans to the destination or the original hospital.
\item \textbf{Diagnostic fidelity.} Does the model retain its ability to distinguish cases from controls? For each destination, we simulated scans of all participants there and calculated baseline accuracy and AUC for that virtual cohort.
\item \textbf{Identity preservation.} Can we match a virtual rescan to the original participant? We compared each virtual rescan with all real scans using correlations between hospital-centered tangent features. We checked whether the closest match belonged to the same person.
\item \textbf{Phenotype preservation.} How much information about age and sex remains? We trained ridge models on real scans and evaluated them on real and virtual scans. We measured age prediction using Pearson's $r$ and sex prediction using AUC.
\end{enumerate}

\subsection{Strategies for consistency}
In addition to ComBat, we tested three ways to use virtual rescans. They differ in when they use the rescans during model development or prediction.

\subsubsection{RVR training} We added $R$ virtual rescans to each training participant's real scan. All versions carried the same diagnostic label. The real scan had weight 1, and the virtual copies together had weight $c$. We used only other training hospitals as destinations, always excluding the test hospital.

We combined this approach with MIDA (RVR+MIDA). The selected configuration used $R=S-2$ and $c=3$. This gives one copy at every hospital except the original and test hospitals. We accounted for the 15 configurations explored in our statistical tests.

\subsubsection{Virtual traveling-subject domain adaptation (VTS-DA)} We compared virtual rescans of the same person to identify which features varied together across hospitals. Using the training hospitals, we estimated the top $K$ principal directions of these within-participant differences. We removed those directions by projection before classification and tested $K \in \{5,10,20,50,100\}$.

\subsubsection{Virtual consensus}
At prediction time, we averaged the model's scores for a participant's real scan and all virtual rescans. This gives one decision based on all hospitals together. To measure the HFR of this predictor, we treated each virtual rescan at hospital $t$ as if it were the participant's real scan at $t$, transported it to every hospital and averaged the resulting scores to obtain the consensus decision at $t$. A participant counted as having a flip if the consensus decision for any $t$ differed from that for the real scan. Because this requires repeated transport, we computed it for a random subset of 150 participants using models without participant characteristics.

\subsection{Robustness analyses}
We checked whether the findings depended on the classifier or on access to unlabeled test data. First, we repeated the audit with ridge regression, logistic regression and a linear support vector machine (SVM), using tangent features alone. Second, we used a \emph{strictly inductive} design. We excluded the test hospital when fitting both the tangent space and the MIDA projection. We fixed the MIDA settings at $\mu=1$ and $h=150$.

\subsection{Controlled simulation}
\label{sec:sim}
Neither dataset includes scans of every participant at every hospital. We therefore cannot observe which predictions would actually change. We built a simulation in which we could generate a scan of each participant at every hospital and calculate the true flip rate under known conditions.

\subsubsection{Generative model} We simulated $p=30$ brain regions. Each participant's underlying connectivity combined a shared baseline, a disease pattern, an age pattern and individual variation. We represented this combination as

\[\Sigma_i = \exp\big(L_0 + y_i\,\delta D + a_i\,\alpha A + \varepsilon_i\big).\]

Here, $L_0$ is the shared baseline, $D$ is a sparse disease pattern and $y_i=\pm1$ indicates the diagnostic group. The matrix $A$ describes the age pattern and $a_i$ is standardized age. The coefficients $\delta$ and $\alpha$ scale the disease and age contributions. The term $\varepsilon_i$ represents symmetric Gaussian noise. We set the diagnostic signal so that a ridge classifier achieved approximately 65\% accuracy, similar to the observed datasets.

Each of $S=8$ hospitals had a different simulated scanner. We modeled its effect by the congruence transformation $H_s\Sigma H_s^{\top}$, where $H_s=\exp(B_s)$ and $B_s$ is a random symmetric matrix. For each scan, we drew $T=150$ time points from $\mathcal N(0, H_s\Sigma_i H_s^{\top})$ and calculated their correlation matrix.

Hospitals varied in sample size (60--120 participants) and disease prevalence (35--60\%). We also varied how much their age distributions differed. Hospital mean ages spanned $[-\Delta,\Delta]$ standard deviations. We used $\Delta\in\{0, 0.75, 1.5, 2.5\}$ to represent no, mild, moderate and strong age differences, respectively.

\subsubsection{Ground truth} We generated a reference rescan for every participant at every other hospital. We changed only the scanner, keeping the underlying connectivity $\Sigma_i$ and time-series noise fixed. We call the HFR calculated from these reference rescans the true HFR within the simulation.

\subsubsection{Compared estimators} We gave RVR access only to the original simulated scans. We first used ordinary hospital means, as in the real-data analysis. We then calculated age-matched Riemannian means by weighting participants so that each hospital's age distribution matched the pooled distribution.

For each approach, we compared the estimated and true HFRs. We also checked whether the two methods agreed on the presence or absence of a flip for each participant--hospital pair. We summarized this agreement as the percentage of matching pairs and as Cohen's kappa, which corrects for agreement expected by chance \cite{cohen1960}. We also report the share of true flips that virtual rescans detected (sensitivity) and the share of virtual-rescan flips that were true flips (precision). Finally, we trained an age model on the original scans and compared its predictions on virtual and ground-truth rescans. We repeated each setting with the same 10 random seeds, so results from different settings are not independent.

\subsection{Statistical analysis}
We compared models on the same participants. We used McNemar's test \cite{mcnemar1947} for paired differences in accuracy and flip status and DeLong's test \cite{delong1988} for AUC. We estimated confidence intervals (CIs) using 1000 bootstrap resamples. In one analysis we resampled participants. In a second, we resampled entire hospitals to account for clustering by site.

A nonsignificant difference alone does not establish equivalence. We therefore used two one-sided tests (TOST) \cite{schuirmann1987} to assess whether changes in performance fell within $\pm 2$ percentage points. We chose this margin because it is about half the spread of baseline accuracy across virtual hospitals on ABIDE (68.0--72.1\%). We used 90\% bootstrap intervals for these tests. We applied a Bonferroni correction for the 15 RVR training configurations and controlled the false discovery rate when testing multiple networks or settings together \cite{bh1995}.

\subsection{Implementation}
We ran all analyses on a standard desktop CPU using Python 3.9.13, NumPy 1.25.0, scikit-learn 1.6.1 \cite{pedregosa2011}, Nilearn 0.12.1 \cite{abraham2014}, pyRiemann 0.11 and neuroCombat 0.2.12. A full run took a few hours per dataset.

We used the publicly available implementation provided by Kunda et al.\ \cite{kunda2023} to reproduce their baseline and MIDA results. The proposed RVR method and RVR training strategy were designed and implemented by the authors. All analysis code is openly available under the MIT license at \url{https://github.com/parhamshafie/riemannian-virtual-rescanning}.

\section{Results}
\label{sec:results}

\subsection{Reproduction of the reference models}
On ABIDE, the baseline achieved 69.7\% accuracy and an AUC of 77.1\%. MIDA achieved 71.6\% accuracy and an AUC of 77.3\% (Table~\ref{tab:main}). These results were consistent with those of Kunda et al.\ \cite{kunda2023}.

On ADHD-200, baseline accuracy was 60.5\% and AUC was 59.9\%. With MIDA, accuracy reached 61.8\% and AUC reached 64.0\%. The diagnostic signal was weaker in this dataset. In particular, the baseline detected only 19.9\% of ADHD cases. This low sensitivity is important when interpreting consistency.

\subsection{Site fidelity and subject identity preservation}
\textbf{Hospital fidelity.} The site classifier assigned 99.7\% of ABIDE virtual rescans and 99.6\% of ADHD-200 virtual rescans to the intended hospital. It assigned only 0.3\% and 0.4\%, respectively, to the original hospital.

\textbf{Diagnostic fidelity.} We simulated scanning the entire cohort at each hospital in turn. On ABIDE, baseline accuracy ranged from 68.0\% to 72.1\% across destinations (AUC 77.1--78.2\%). On ADHD-200, accuracy ranged from 58.7\% to 63.1\% (AUC 56.0--63.5\%). These values were close to those for real scans (Fig.~\ref{fig:validation}a).

\textbf{Identity preservation.} The closest real scan belonged to the same person for 99.9\% of 2070 virtual rescans tested on ABIDE and 100\% of 1860 on ADHD-200. A chance match would occur about 0.1\% of the time.

\textbf{Phenotype preservation.} Sex remained predictable, although AUC fell from 79.4\% on real scans to 69.9\% on virtual scans for ABIDE and from 84.0\% to 81.6\% for ADHD-200. Age prediction deteriorated more sharply. The correlation between predicted and actual age fell from $r=0.81$ to $0.24$ on ABIDE and from $0.82$ to $0.29$ on ADHD-200 (Fig.~\ref{fig:validation}b). We examine this loss in the simulation and Discussion.

\subsection{How often did individual predictions change?}
\begin{figure}[H]
\begin{adjustwidth}{-\extralength}{0cm}
\centering
\includegraphics[width=\linewidth]{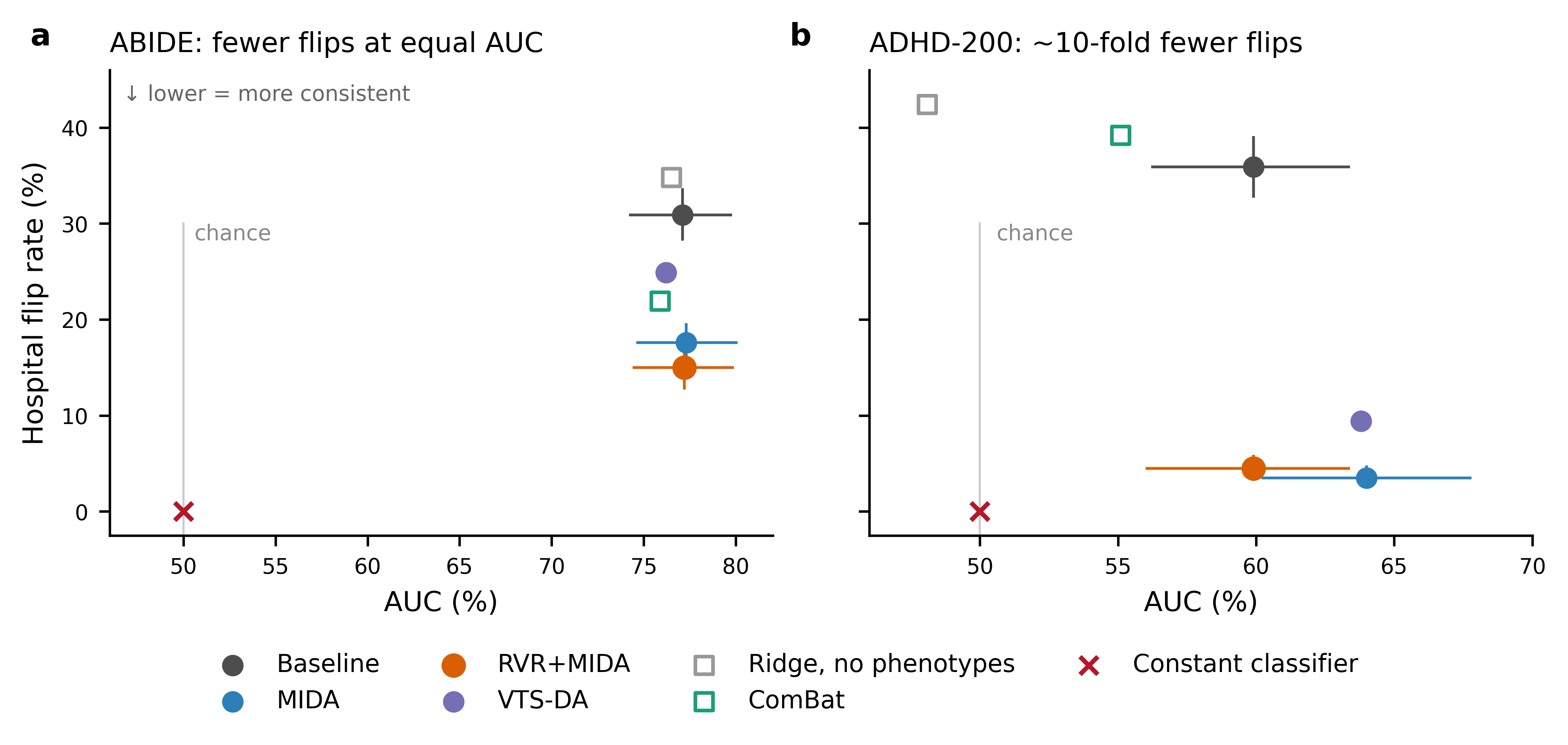}
\caption{Discrimination (AUC) versus consistency (Hospital Flip Rate) on (a) ABIDE and (b) ADHD-200. Filled markers: models with phenotypic covariates; error bars are 95\% bootstrap intervals over participants. Open squares: models without phenotypes (ridge, and ComBat followed by ridge), not directly comparable to filled markers. The red cross marks a classifier that gives everyone the same diagnosis: perfectly consistent and useless, which is why the HFR must always be read together with AUC.}
\label{fig:auc_flip}
\end{adjustwidth}
\end{figure}

The baseline prediction changed at least once for about one in three participants (Table~\ref{tab:main} and Fig.~\ref{fig:auc_flip}). On ABIDE, the baseline achieved 69.7\% accuracy, yet 30.9\% of participants had a flip (95\% CI 28.2--33.7\%). On ADHD-200, 35.9\% had a flip (95\% CI 32.7--39.1\%).

Resampling whole hospitals gave similar intervals for ABIDE (28.1--33.8\%) and ADHD-200 (30.0--41.6\%). This suggests that the finding was unlikely to depend on a single site.

The probability was lower when we considered just one randomly selected alternative hospital. It was 10.5\% on ABIDE and 12.4\% on ADHD-200. A participant can therefore have a stable prediction at most hospitals and still experience a flip somewhere. Pooled accuracy alone cannot show either pattern.

\begin{table}[H]
\begin{adjustwidth}{-\extralength}{0cm}
\centering
\caption{Discrimination and hospital consistency under leave-one-hospital-out validation. ACC: accuracy; BACC: balanced accuracy; HFR: share of participants whose diagnosis changes at $\geq 1$ virtual hospital (95\% bootstrap CI over participants); mean flip: average share of other hospitals at which the diagnosis changes. All values in \%. Paired differences in the text were computed from unrounded values.}
\label{tab:main}
\small
\resizebox{\linewidth}{!}{%
\begin{tabular}{llccccc}
\toprule
Dataset & Model & ACC & BACC & AUC & HFR [95\% CI] & Mean flip \\
\midrule
\multirow{5}{*}{ABIDE}
 & Baseline (tangent + ridge) & 69.7 & 69.6 & 77.1 & 30.9 [28.2, 33.7] & 10.5 \\
 & MIDA \cite{kunda2023}      & 71.6 & 71.5 & 77.3 & 17.6 [15.2, 19.6] & 5.0 \\
 & RVR + MIDA (ours)          & 71.6 & 71.5 & 77.2 & \textbf{15.0} [12.7, 17.1] & \textbf{4.7} \\
 & VTS-DA, $K=10$ (ours)      & 69.0 & --   & 76.2 & 24.9 & 9.3 \\
 & Baseline + consensus (ours) & \textbf{72.8} & -- & \textbf{77.9} & --$^{a}$ & -- \\
\midrule
\multirow{5}{*}{ADHD-200}
 & Baseline (tangent + ridge) & 60.5 & 52.9 & 59.9 & 35.9 [32.7, 39.1] & 12.4 \\
 & MIDA \cite{kunda2023}      & 61.8 & \textbf{56.2} & \textbf{64.0} & \textbf{3.5} [2.4, 4.8] & \textbf{1.5} \\
 & RVR + MIDA (ours)          & 59.2 & 54.3 & 59.9 & 4.5 [3.2, 5.9] & 1.8 \\
 & VTS-DA, $K=10$ (ours)      & \textbf{63.1} & -- & 63.8 & 9.4 & 5.8 \\
 & Baseline + consensus (ours) & 61.3 & -- & 60.9 & --$^{a}$ & -- \\
\bottomrule
\multicolumn{7}{l}{\footnotesize $^{a}$Consensus gives one diagnosis per participant; its flip rate is reported in the text for a 150-participant subset.}
\end{tabular}}
\end{adjustwidth}
\end{table}

\subsection{How did harmonization affect consistency and accuracy?}
\textbf{Consistency.} MIDA reduced the HFR by 43\% relative to baseline on ABIDE and by 90\% on ADHD-200. On ABIDE, the rate fell from 30.9\% to 17.6\% (paired difference $-13.4$ percentage points, 95\% CI $-16.7$ to $-10.1$, McNemar $p = 7\times10^{-14}$). On ADHD-200, it fell from 35.9\% to 3.5\% (difference $-32.4$ points, 95\% CI $-35.5$ to $-29.4$, $p = 2\times10^{-79}$).

\textbf{Accuracy.} Neither dataset showed a statistically significant gain in accuracy. The estimated gain was $+2.0$ points on ABIDE (CI $-1.0$ to $4.8$, $p=0.21$) and $+1.3$ points on ADHD-200 (CI $-1.2$ to $3.7$, $p=0.34$).

\textbf{Discrimination.} On ABIDE, we found no significant change in AUC ($p=0.87$). On ADHD-200, MIDA improved both consistency and discrimination. AUC rose by 4.1 points ($p=5.6\times10^{-4}$, 90\% CI 2.1 to 6.1) and balanced accuracy rose by 3.3 points (90\% CI 1.1 to 5.3).

\textbf{ComBat.} We compared ComBat with a ridge classifier that also excluded participant characteristics. On ABIDE, ComBat reduced the HFR from 34.8\% to 21.9\%, while AUC changed from 76.5\% to 75.9\%. On ADHD-200, the unadjusted model had little diagnostic signal (AUC 48.1\%). ComBat increased AUC to 55.1\%. The HFR fell only slightly, from 42.4\% to 39.2\%, providing little evidence of a comparable consistency gain.

\subsection{Training on virtual rescans improved consistency on ABIDE}
\begin{figure}[H]
\begin{adjustwidth}{-\extralength}{0cm}
\centering
\includegraphics[width=\linewidth]{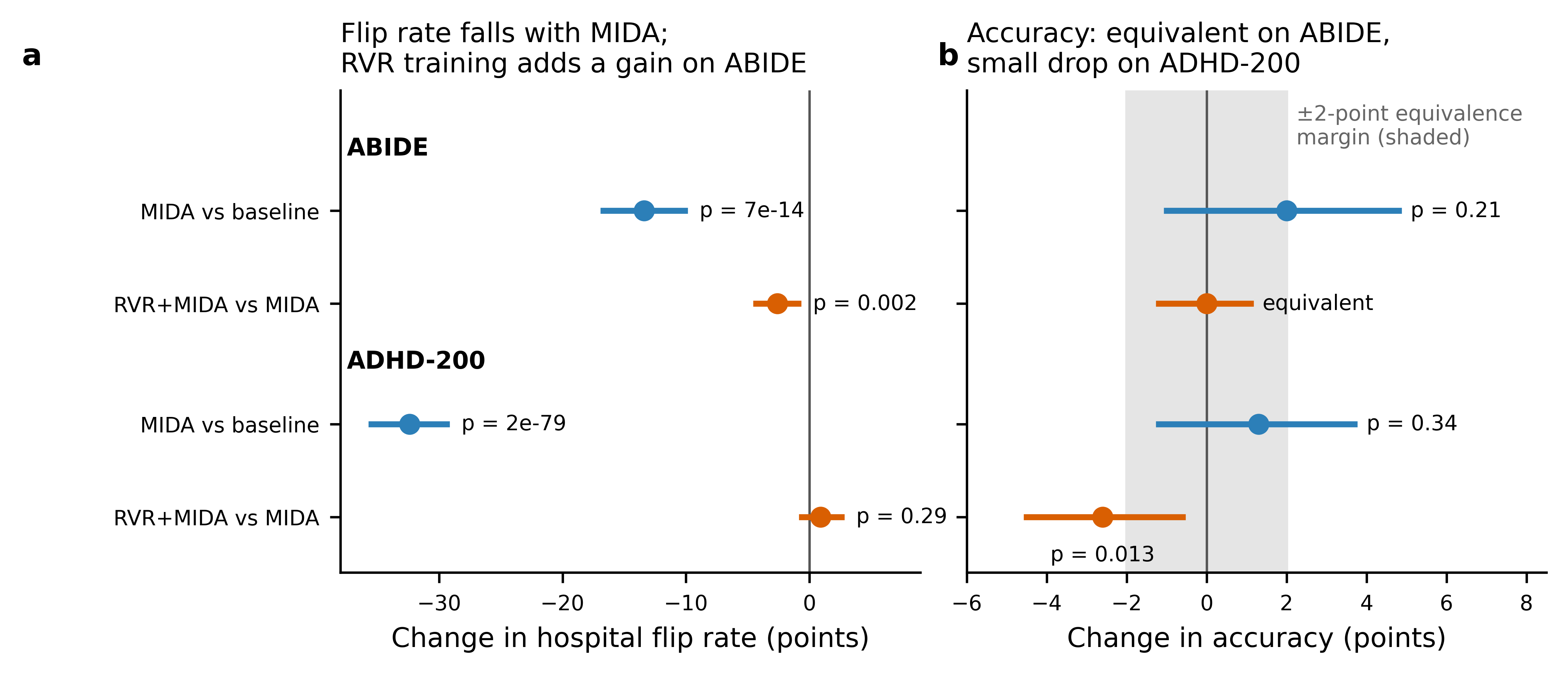}
\caption{Paired effects of harmonization (MIDA vs baseline) and of training on virtual rescans (RVR+MIDA vs MIDA) on the same participants. (a) Change in Hospital Flip Rate; (b) change in accuracy. Points are paired differences in percentage points, bars are 95\% bootstrap intervals over participants, p-values are from McNemar's test. Grey band: $\pm2$-point equivalence margin. On ABIDE, both steps reduce flips significantly while accuracy stays within the margin.}
\label{fig:effects}
\end{adjustwidth}
\end{figure}

On ABIDE, RVR+MIDA had the lowest HFR among the models evaluated across virtual hospitals (Table~\ref{tab:main}, Fig.~\ref{fig:effects}). The rate was 15.0\%, compared with 30.9\% for the baseline and 17.6\% for MIDA alone. This represents a 51\% reduction relative to baseline (McNemar $p=4\times10^{-19}$). Relative to MIDA alone, the reduction was 15\% (paired difference $-2.6$ percentage points, 95\% CI $-4.3$ to $-0.9$, $p=0.002$, Bonferroni-corrected $p=0.04$).

The two models differed in which participants had stable predictions. For 51 participants, predictions were stable only with RVR+MIDA. For 24, predictions were stable only with MIDA. With RVR+MIDA, the probability of a flip at a randomly selected alternative hospital was 4.7\%, the lowest observed. The highest flip rate for any hospital pair fell from 40\% with the baseline to 24\% with RVR+MIDA (Fig.~\ref{fig:matrices}).

RVR+MIDA achieved 71.6\% accuracy, 71.5\% balanced accuracy and 77.2\% AUC. All three measures were statistically equivalent to MIDA alone within the $\pm 2$-point margin. The 90\% CIs for the paired differences in the TOST analysis were $-0.97$ to $0.97$ for accuracy, $-0.89$ to $0.96$ for balanced accuracy and $-0.46$ to $0.25$ for AUC. The lowest accuracy across virtual hospitals was 68.0\% for the baseline, 69.2\% for MIDA and 70.0\% for RVR+MIDA.

On ADHD-200, adding RVR training to MIDA did not improve consistency. The HFR rose from 3.5\% to 4.5\% ($p=0.29$), and accuracy fell by 2.6 percentage points ($p=0.013$). We consider possible reasons in Section~\ref{sec:datasets}.

\subsubsection{Other uses of virtual rescans} With $K=10$, VTS-DA reduced the baseline HFR to 24.9\% on ABIDE and 9.4\% on ADHD-200.

Virtual consensus produced one prediction per person by averaging scores across hospitals. On ABIDE, it raised baseline accuracy by 3.1 percentage points to 72.8\% ($p<0.001$, AUC 77.9\%). This was the highest accuracy in the study.

We also examined consensus in random subsets of 150 participants using models without participant characteristics. On ABIDE, the HFR fell from 34.7\% to 1.3\%, and accuracy rose from 70.0\% to 72.7\%. On ADHD-200, the HFR fell from 42.7\% to 1.3\%, and accuracy rose from 56.7\% to 57.3\%. In these subsets, almost all consensus predictions were stable across hospitals.

\subsection{Which hospitals and participants showed the most changes?}
\begin{figure}[H]
\begin{adjustwidth}{-\extralength}{0cm}
\centering
\includegraphics[width=\linewidth]{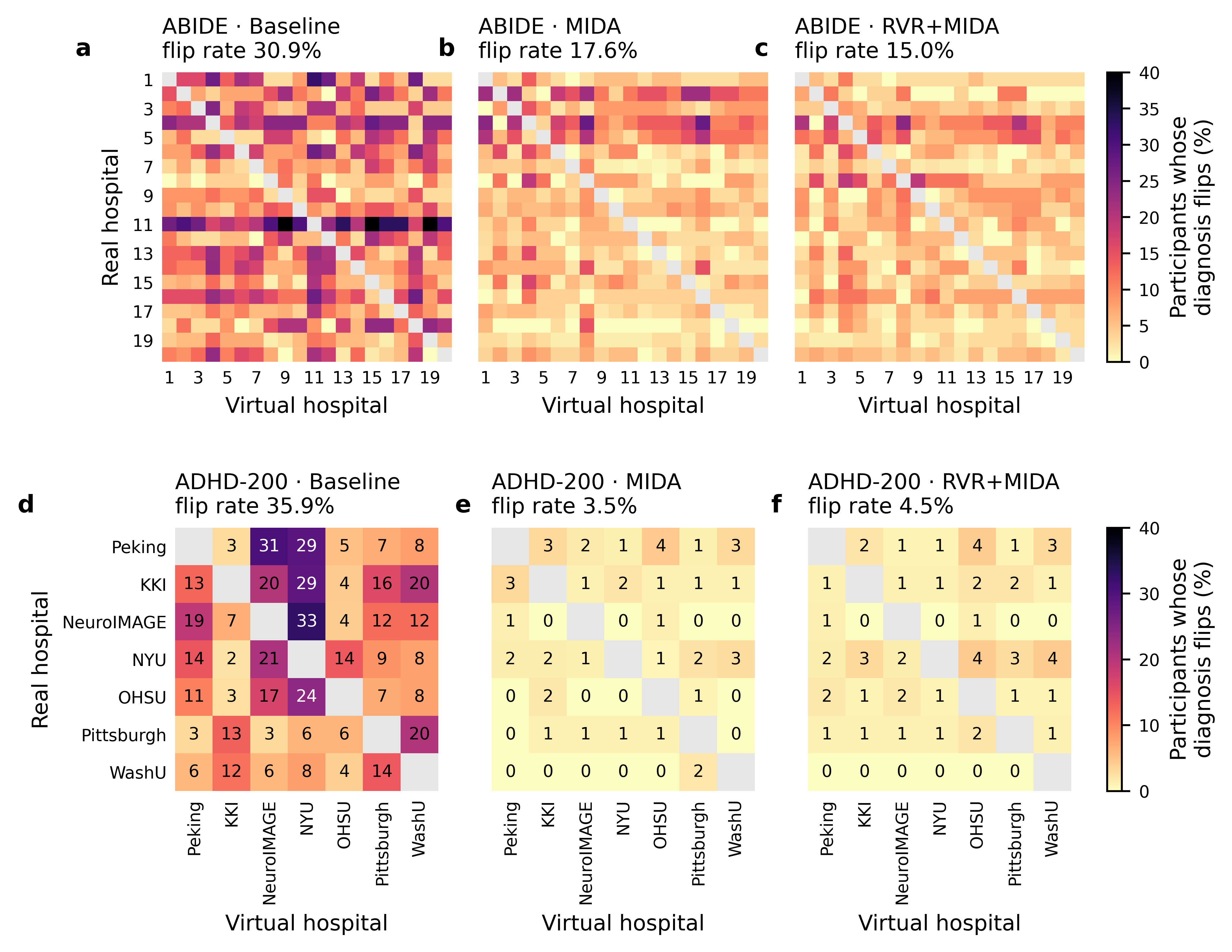}
\caption{Hospital-by-hospital flip matrices. Cell $(s,t)$: share of participants scanned at hospital $s$ whose diagnosis changes when their scan is moved to hospital $t$. (a--c) ABIDE, hospitals numbered alphabetically: 1 CALTECH, 2 CMU, 3 KKI, 4 LEUVEN\_1, 5 LEUVEN\_2, 6 MAX\_MUN, 7 NYU, 8 OHSU, 9 OLIN, 10 PITT, 11 SBL, 12 SDSU, 13 STANFORD, 14 TRINITY, 15 UCLA\_1, 16 UCLA\_2, 17 UM\_1, 18 UM\_2, 19 USM, 20 YALE. (d--f) ADHD-200. The diagonal is undefined (grey). One colour scale for all panels.}
\label{fig:matrices}
\end{adjustwidth}
\end{figure}

The flip matrices show that some hospital pairs produced more changes than others (Fig.~\ref{fig:matrices}). On ABIDE, baseline flip rates reached 40\% for some transfers, particularly those originating at SBL (hospital 11). On ADHD-200, the largest changes occurred when NYU was the destination. Up to 33\% of participants from a single source hospital changed classification. The corresponding rate for transfers from Peking to NeuroIMAGE was 31\%. Harmonization reduced flips across many hospital pairs.

\begin{figure}[H]
\begin{adjustwidth}{-\extralength}{0cm}
\centering
\includegraphics[width=\linewidth]{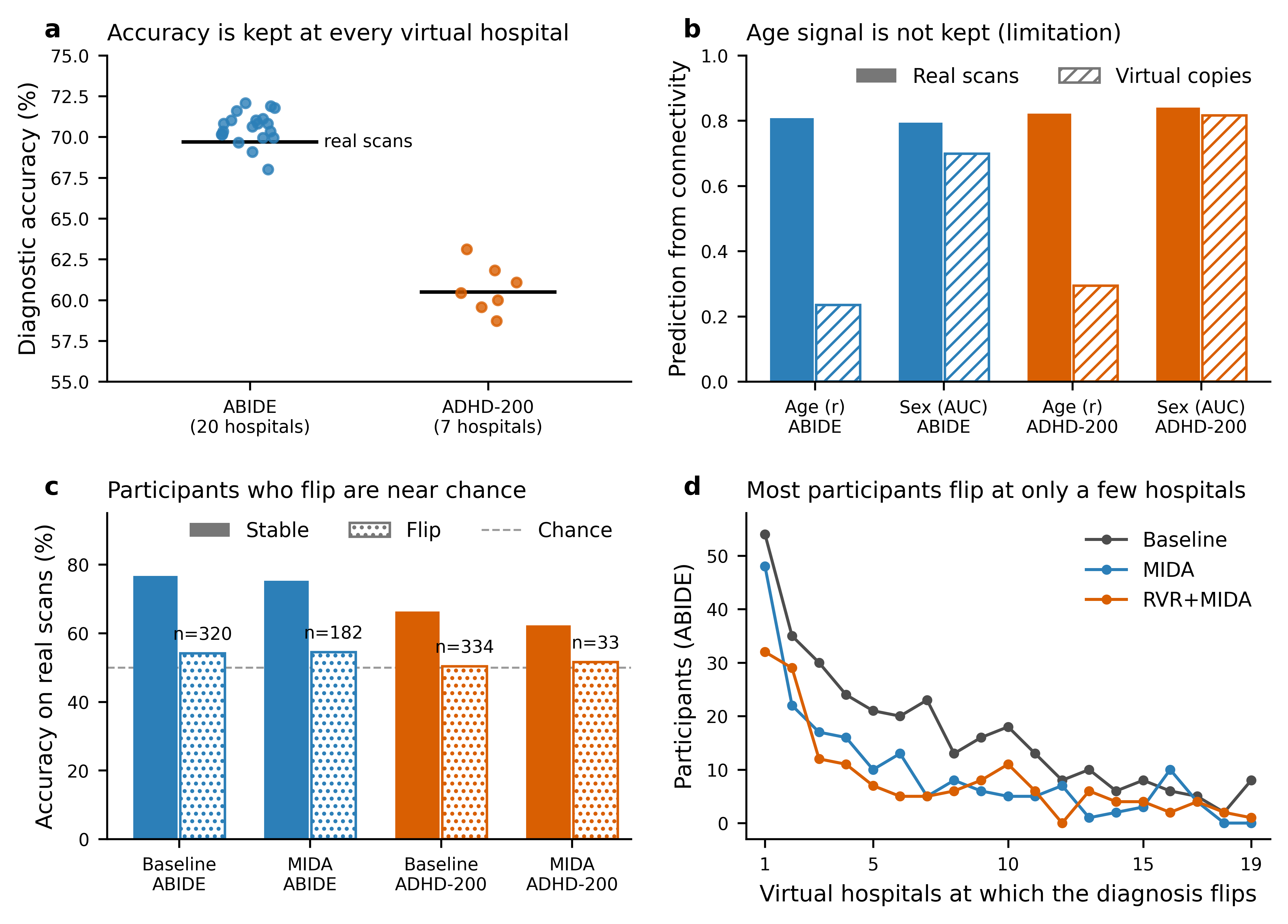}
\caption{What virtual rescans keep, and who flips. (a) Baseline accuracy when every participant is moved to one virtual hospital (one dot per hospital); the black bar is the accuracy on real scans. (b) Age (Pearson $r$) and sex (AUC) predicted from real scans and from virtual copies: sex is largely kept, age is not. (c) Accuracy on real scans for participants whose diagnosis never changes (stable) and for those whose diagnosis changes at $\geq 1$ virtual hospital (flip); $n$ is the number of flipping participants. (d) Number of virtual hospitals at which the diagnosis changes, among ABIDE participants who flip.}
\label{fig:validation}
\end{adjustwidth}
\end{figure}

Flips were more frequent when the classifier was uncertain. On ABIDE, the baseline correctly classified 54.1\% of participants with a flip on their original scan, compared with 76.6\% of those with stable predictions (Fig.~\ref{fig:validation}c). The same pattern appeared with MIDA on ABIDE (54.4\% versus 75.3\%) and on ADHD-200 (50.3\% versus 66.3\%). Most participants with a flip changed classification at only a few destinations (Fig.~\ref{fig:validation}d).

Once we accounted for classifier confidence, measured by the absolute score, knowing whether a flip occurred added little information about errors. We therefore use flips to audit and compare models. We do not recommend using a flip to judge the reliability of an individual prediction.

\subsection{Robustness}
Our robustness analyses show that hospital dependence is not specific to ridge regression. On ABIDE, ridge regression, logistic regression and a linear SVM achieved nearly identical AUCs (76.5--77.4\%) and HFRs (34.8--35.9\%). On ADHD-200, models without phenotypic information showed limited diagnostic performance. Logistic regression classified almost all participants as controls (sensitivity 0.3\%), resulting in a deceptively low HFR of 5.1\%. This behavior resembles the failure mode illustrated in Fig.~\ref{fig:auc_flip}, highlighting the importance of interpreting the HFR alongside balanced accuracy and AUC.

When we excluded the test hospital from preprocessing and MIDA fitting, the two datasets behaved differently. On ADHD-200, the HFR was 42.3\% for the inductive baseline and 3.4\% for inductive MIDA. This pattern resembled the transductive results, although discrimination without participant characteristics was near chance (AUC 47.8\% and 46.8\%, respectively).

On ABIDE, the inductive baseline performed much like the transductive baseline (69.3\% accuracy, 76.5\% AUC, 34.8\% HFR). With fixed settings, inductive MIDA increased the HFR to 39.4\%. Accuracy fell to 67.1\% and AUC to 74.1\%.

In this ABIDE configuration, MIDA improved consistency only when it learned the projection using unlabeled scans from every hospital, including the test hospital. A new hospital would therefore need to provide connectivity matrices before the model was applied there. It would not need to provide diagnoses.

\subsection{Controlled simulation}
We generated 40 datasets covering four levels of age differences and 10 random seeds per level. We analyzed each dataset twice, using ordinary and age-matched hospital means (Fig.~\ref{fig:sim}). The classifier achieved $65.2\%$ accuracy and $71.5\%$ AUC. The true HFR ranged from 21\% to 35\%. These values were broadly similar to those observed in the real datasets.

\subsubsection{Did virtual rescans identify the same flips?} For 93.7\% of participant--hospital pairs, virtual and ground-truth rescans agreed on whether the prediction changed (range across runs 89.8--95.8\%). This percentage includes agreement both when a flip occurred and when no flip occurred. Because most pairs did not flip, agreement expected by chance was 73.4\%; chance-corrected agreement was substantial (Cohen's $\kappa=0.76$, range across runs 0.56--0.85). Virtual rescans detected 81.1\% of true flips, and 78.1\% of the flips they predicted were true flips.

For a randomly chosen destination, the average probability of a flip was 16.2\% with virtual rescans and 15.6\% with ground-truth rescans. Across runs, the estimated HFR correlated with the true HFR ($r=0.63$; 95\% CI 0.35--0.86). Because the same 10 random seeds were used in all four age settings, we obtained this interval by bootstrap resampling of seeds rather than of runs. The correlation was weaker under strong age differences ($r=0.39$ across 10 seeds). Virtual rescanning overestimated the true HFR by 3.1 percentage points on average.

\subsubsection{Flip estimates are robust to population differences} Agreement with true flips stayed high when hospitals had very different age distributions (94.2\% with no age difference and 92.8\% with a strong one; Fig.~\ref{fig:sim}b). These results suggest that flip estimates remain relatively robust to population differences under the simulated conditions.

\subsubsection{How much age information survived?} 
\begin{figure}[H]
\begin{adjustwidth}{-\extralength}{0cm}
\centering
\includegraphics[width=\linewidth]{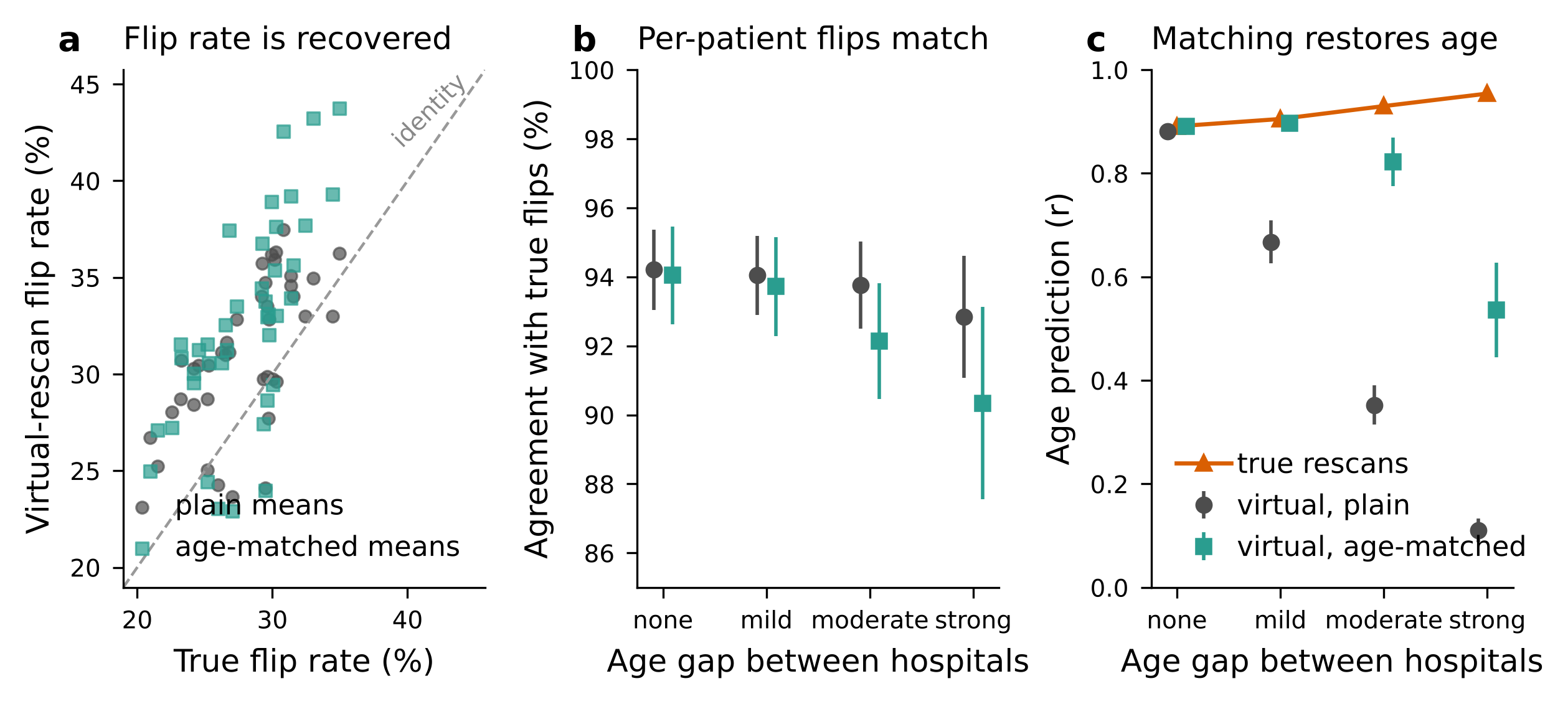}
\caption{Controlled simulation with known ground truth (8 hospitals, 4 levels of age difference between hospitals, 10 runs each). (a) Flip rate from virtual rescans against the true flip rate from real rescans of the same simulated participants; dashed line: identity. (b) Share of participant--hospital pairs in which virtual and true rescans agree on whether the diagnosis flips. (c) Age predicted from rescans (Pearson $r$): plain virtual rescans lose the age signal as hospitals differ more in age, and age-matched hospital means restore most of it. Points and bars in (b, c): mean $\pm$ SD over runs.}
\label{fig:sim}
\end{adjustwidth}
\end{figure}

The simulation reproduced the loss of age information observed in the real data. With ordinary hospital means, the correlation between predicted and actual age declined as age differences increased. The values were $r=0.88$, $0.67$, $0.35$ and $0.11$ for no, mild, moderate and strong differences, respectively. Ground-truth rescans retained the age signal throughout ($r\geq0.89$, Fig.~\ref{fig:sim}c). The decline on ABIDE (from $r=0.81$ to $0.24$) fell between the moderate and strong simulation settings.

Age matching improved the correlations to $r=0.90$ for mild, $0.82$ for moderate and $0.54$ for strong differences. Agreement on flip status remained high at 92.6\%. These findings suggest that ordinary hospital means capture differences in the people scanned as well as scanner effects. Matching age distributions can reduce this problem, although it did not fully restore age information under strong differences.

\section{Discussion}
\label{sec:discussion}

\subsection{Principal findings}
The baseline models changed their predictions for about one in three participants under virtual rescanning. Pooled accuracy did not reveal these changes. RVR allowed us to examine them using existing scans, and the HFR summarized how many people were affected.

MIDA reduced the HFR by 43\% on ABIDE and 90\% on ADHD-200. On ABIDE, adding RVR training more than halved the baseline HFR and reduced it by a further 15\% relative to the reference MIDA model, with equivalent accuracy. On ADHD-200, where MIDA alone already left only 3.5\% of participants with a flip, RVR training gave no further gain and reduced accuracy slightly. Below we discuss why the two datasets differed and what this implies.

\subsection{Why the two datasets responded differently}
\label{sec:datasets}
Harmonization and RVR training had different effects on the two datasets. MIDA removed 90\% of flips on ADHD-200 but 43\% on ABIDE, whereas RVR training added a significant gain on ABIDE but not on ADHD-200. We consider these results together because they suggest a common explanation: each method helped in proportion to the hospital-related instability that remained.

\textbf{Why MIDA worked better on ADHD-200.} Three features of the data may contribute. First, the diagnostic signal was weaker on ADHD-200 (baseline AUC 59.9\% versus 77.1\% on ABIDE). The baseline classifier may therefore have relied relatively more on hospital-related variation, and many of its scores lay close to the decision boundary, where small hospital shifts change the prediction (Fig.~\ref{fig:validation}c). Removing hospital information in this situation removes much of what drives flips. Second, ADHD-200 has 7 hospitals rather than 20, so MIDA must make the features independent of fewer hospital indicators. Third, ABIDE hospitals differ more in whom they scan: participant ages span 6.5 to 64 years, compared with 7.1 to 26.3 years in ADHD-200 (Table~\ref{tab:data}). When hospital and population differences are entangled, it is harder to remove hospital information without also removing biologically meaningful variation, so some hospital dependence may remain. The low ADHD-200 rate did not arise from near-constant predictions, because MIDA also gave the highest balanced accuracy (56.2\%) and AUC (64.0\%) on this dataset. We did not test these explanations directly.

\textbf{Why RVR training helped only on ABIDE.} After MIDA, 17.6\% of ABIDE participants still had a flip, compared with only 3.5\% of ADHD-200 participants. RVR training reduced the remaining instability where there was room to do so. On ADHD-200, little instability remained, and each training participant contributed only five virtual copies, compared with 18 on ABIDE. Because the diagnostic signal was also weak, the additional copies may have contributed more hospital variation than diagnostic information, which may explain the small loss of accuracy (2.6 percentage points).

\textbf{What this implies.} We therefore do not interpret the ADHD-200 result as a failure of the approach. Together, the two datasets show when RVR training is worth applying. When the HFR remains substantial after harmonization, as on ABIDE, RVR training can reduce it further at equivalent accuracy. When harmonization already leaves few flips, as on ADHD-200, it brings no benefit and may cost accuracy. We therefore hypothesize that the HFR remaining after harmonization can indicate whether this additional training step is worthwhile; testing this on further datasets is needed.

\subsection{Why consistency deserves its own metric}
Why should consistency matter when accuracy barely changes? First, a group average can hide how a model treats an individual. Even a model with 70\% accuracy may give a different answer for the same person when the hospital changes. This illustrates the concern about arbitrary decisions raised in research on predictive multiplicity \cite{marx2020,black2022}.

Second, frequent changes may indicate that the model relies partly on features associated with the hospital. This makes its behavior at a new hospital harder to predict \cite{zech2018,futoma2020,damour2022}.

Third, consistency affects how we judge harmonization. If we had evaluated MIDA and ComBat solely by gains in accuracy, we might have dismissed harmonization as ineffective. Measuring consistency revealed that MIDA reduced the HFR by 43\% to 90\% across the two datasets.

Consistency alone can also mislead. A classifier that always predicts the same class never flips. On ADHD-200, logistic regression without participant characteristics came close to this extreme. It classified nearly everyone as a control and identified only 0.3\% of ADHD cases. We recommend plotting HFR against AUC (Fig.~\ref{fig:auc_flip}) and reporting balanced accuracy and sensitivity alongside them.

\subsection{What virtual rescans can and cannot tell us}
Virtual rescans retained several important properties of the original scans. The site classifier identified the destination hospital in more than 99\% of cases. Diagnostic accuracy remained close to that observed on real scans, and the closest real scan almost always belonged to the same participant. Yet much of the information used to predict age disappeared.

A hospital mean reflects both how scans are acquired (measurement) and who undergoes scanning (sampling) \cite{yamashita2019}. ABIDE sites differ substantially in age range. Some scan mostly children and others mostly adults. When we transfer a child's scan to a hospital that scans mostly adults, the procedure may also shift the connectivity pattern toward that of an older person.

The HFR therefore estimates sensitivity to the hospital context as a whole. It cannot isolate the contribution of scanner hardware from differences in protocols or patient populations.

One way to reduce this problem is to estimate hospital means from participants matched on age and sex. Our simulation tested age matching. With ordinary means, age information declined as the hospitals' age distributions diverged. Even then, agreement on flip status exceeded 92\%. Age matching recovered much of the lost age information (Fig.~\ref{fig:sim}).

Under these simulated conditions, ordinary means were useful for estimating flips. We favor age-matched means when preserving age information is important. The strongest test would compare virtual rescans with actual scans of the same people at different hospitals \cite{yamashita2019}. Neither dataset provides such observations across all sites.

\subsection{Implications for practice}
\textbf{Model evaluation.} Researchers can add the HFR to leave-one-site-out evaluation using existing connectivity matrices and hospital identifiers. Computing the rate requires no new scans or diagnostic labels. For harmonization studies, it addresses a clinically relevant question beyond the usual tests of whether a classifier can recognize the site \cite{hu2023}. The flip matrix can also identify pairs of hospitals that warrant closer quality checks or additional data collection.

\textbf{Applying a model at a new hospital.} When unlabeled scans are available from the new hospital, transductive harmonization with RVR training is worth evaluating. On ABIDE, it gave the lowest HFR among the directly audited models while maintaining MIDA's accuracy. The HFR of the harmonized model indicates whether this step is needed; on ADHD-200 it was not.

When the hospital cannot share unlabeled scans for fitting the projection, virtual consensus offers another approach. In the ABIDE subset, it reduced the HFR from 34.7\% to 1.3\% while improving accuracy. Applying this approach still requires the reference information needed to generate virtual rescans.

\subsection{Limitations}
We identified seven limitations.
\begin{enumerate}
\item \textbf{Simulated rescans.} Virtual rescans approximate site effects. Ordinary hospital means combine measurement and population differences, which may explain the loss of age information. Age matching largely restored this information in simulation. Confirmation requires real traveling-subject data.
\item \textbf{Individual variation.} A single mean represents each hospital. This approach cannot capture scanner effects that vary from person to person.
\item \textbf{Access to test data.} Our main analyses followed the transductive design of Kunda et al.\ \cite{kunda2023}. On ABIDE, MIDA's consistency gain disappeared when we excluded unlabeled test-site scans from fitting. In the configuration tested, the gain depended on access to those scans. Virtual consensus does not require fitting a MIDA projection on the new hospital's data.
\item \textbf{Model selection.} We selected RVR training settings from 15 configurations. We corrected for multiple comparisons, but an independent test set would provide stronger evidence.
\item \textbf{Weak diagnostic signal.} Our ADHD-200 pipeline had limited ability to distinguish cases from controls. This limits what its consistency results can establish.
\item \textbf{Model and atlas choice.} We evaluated linear models and one atlas per dataset. Other models or brain parcellations may give different results.
\item \textbf{Comparability.} The two datasets used different versions of CC200. Comparisons between datasets are therefore qualitative.
\end{enumerate}

\section{Conclusions}
\label{sec:conclusion}
Accuracy tells us how often a model is correct across a group. The Hospital Flip Rate tells us how often an individual's prediction changes at least once under virtual rescanning. Using existing multi-site connectivity data, we found that baseline predictions changed for about one in three participants in both datasets.

On ABIDE, training with virtual rescans and MIDA more than halved the baseline HFR. It also reduced the HFR by 15\% relative to MIDA alone while maintaining equivalent accuracy. On ADHD-200, where MIDA alone left only 3.5\% of participants with a flip, the same strategy gave no further gain. The HFR can therefore show how consistent a model is and may indicate whether additional training is worthwhile. We recommend that researchers report consistency alongside accuracy and explicitly evaluate both when training multi-site diagnostic models.

\vspace{6pt}

\authorcontributions{Conceptualization, P.S.;  methodology, P.S. and J.C; software, P.S.; validation, P.S., J.C. and M.H.; formal analysis, P.S.; investigation, P.S.; writing, original draft preparation, P.S.; writing, review and editing, J.C. and M.H.; visualization, P.S.; supervision, P.S. and M.H.; project administration, P.S. All authors have read and agreed to the published version of the manuscript.}

\institutionalreview{Ethical review and approval were waived for this study because it used only publicly available, de-identified data (ABIDE~I and ADHD-200) that were collected with the approval of the contributing institutions' ethics boards.}

\informedconsent{Informed consent was obtained from all participants (or their guardians) by the original data-collecting sites. Not applicable to this secondary analysis of de-identified public data.}

\dataavailability{This study used two publicly available, de-identified datasets. The ABIDE~I data processed with the C-PAC pipeline are available from the Preprocessed Connectomes Project at \url{https://preprocessed-connectomes-project.org/abide/download.html}. The ADHD-200 data processed with the Athena pipeline are available from the Neuro Bureau via NITRC at \url{https://neurobureau.projects.nitrc.org/ADHD200/Data.html}. No new participant data were collected. The analysis code is available at \url{https://github.com/parhamshafie/riemannian-virtual-rescanning}.}

\section*{Acknowledgments}

We thank the ABIDE and ADHD-200 consortia, the contributing 
sites, and the Preprocessed Connectomes Project for making 
their data openly available. The authors used OpenAI Codex 
to assist with debugging and improving the readability and 
structure of selected portions of their original RVR and 
RVR training code. ChatGPT (OpenAI) was used for manuscript 
review and language refinement. The authors reviewed and 
edited all AI-assisted contributions and take full 
responsibility for the content of this manuscript.

\conflictsofinterest{The authors declare no conflicts of interest.}

\abbreviations{Abbreviations}{
The following abbreviations are used in this manuscript:\\

\noindent
\begin{tabular}{@{}ll}
ABIDE & Autism Brain Imaging Data Exchange\\
ADHD & Attention-deficit/hyperactivity disorder\\
ASD & Autism spectrum disorder\\
AUC & Area under the receiver operating characteristic curve\\
HFR & Hospital Flip Rate\\
MIDA & Maximum Independence Domain Adaptation\\
RVR & Riemannian virtual rescanning\\
RVR+MIDA & MIDA with RVR training\\
SPD & Symmetric positive-definite\\
TOST & Two one-sided tests\\
VTS-DA & Virtual traveling-subject domain adaptation
\end{tabular}
}


\begin{adjustwidth}{-\extralength}{0cm}
\reftitle{References}
\bibliography{refs}
\PublishersNote{}
\end{adjustwidth}
\end{document}